\documentclass{article}
\usepackage{microtype}
\usepackage{graphicx}
\usepackage{booktabs}
\usepackage{multirow}
\usepackage{amsmath}
\usepackage{amssymb}
\usepackage{mathtools}
\usepackage{amsthm}
\usepackage{hyperref}
\usepackage[capitalize,noabbrev]{cleveref}
\usepackage{fvextra}
\usepackage{enumitem}
\usepackage[accepted]{icml2025}
\makeatletter
\renewcommand{\Notice@String}{}
\makeatother

\crefname{proposition}{Proposition}{Propositions}

\graphicspath{{figures/}}

\icmltitlerunning{Generation Over Optimization}

\begin{document}

\twocolumn[
\icmltitle{
Can Large Language Models Directly Construct Neural Robot Policies?
}

\icmlsetsymbol{equal}{*}

\begin{icmlauthorlist}
\icmlauthor{Qian Ye}{equal,weride}
\icmlauthor{Xinlin Wang}{equal,weride}
\icmlauthor{Jianyu Wang}{weride}
\icmlauthor{Zhen Wang}{weride}
\icmlauthor{Lu Chen}{weride}
\end{icmlauthorlist}

\begin{center}
{\small qian.ye@weride.ai \quad xinlin.wang@weride.ai \quad jianyu.wang@weride.ai \quad zhen.wang@weride.ai \quad lu.chen@weride.ai}
\end{center}

\icmlaffiliation{weride}{Jingshuo.ai}

\icmlcorrespondingauthor{Jianyu Wang}{jianyu.wang@weride.ai}

\icmlkeywords{Machine Learning, Spiking Neural Networks, Vision-Language-Action, Large Language Models, Robot Manipulation}

\vskip 0.3in
]

\printAffiliationsAndNotice{\icmlEqualContribution}

\begin{abstract}
Can pretrained large language models (LLMs) use their computational
knowledge to directly construct smaller neural policies that
independently perform multiple robotic manipulation tasks?
We introduce \textbf{LAW} (LLM Authors Weights), a method for
constructing neural policies through weight-space programming (WSP).
Given task instructions, admissible policy inputs, and access to a
development environment, an LLM designs a network architecture and sets
its parameters directly or through explicit rules.
The LLM iteratively refines both using closed-loop execution
traces, without gradient-based policy training.
Our analysis examines when a Transformer can represent this mapping
and how task information requirements, the value of feedback,
and the information a policy retains affect the feasibility of direct
construction.
We evaluate policies constructed by several LLMs on all 40 LIBERO tasks.
On the official LIBERO benchmark, the best artificial neural
network (ANN) and spiking neural network (SNN) policies achieve average success rates of \textbf{91.60\%}
and \textbf{94.25\%}, respectively.
Each policy uses a single set of frozen parameters across all tasks
and requires no LLM at inference time.
On LIBERO-Plus, although the best policies degrade under changed
viewpoints and instructions, they tolerate new object layouts and robot
initial states.
Selected gradient updates and rollout-based tuning of eight control weights
further raise the ANN to \textbf{96.15\%}, whereas training all its control
weights on demonstrations lowers success.
\end{abstract}    

\begin{figure*}[t]
    \centering
    \includegraphics[width=0.85\textwidth]{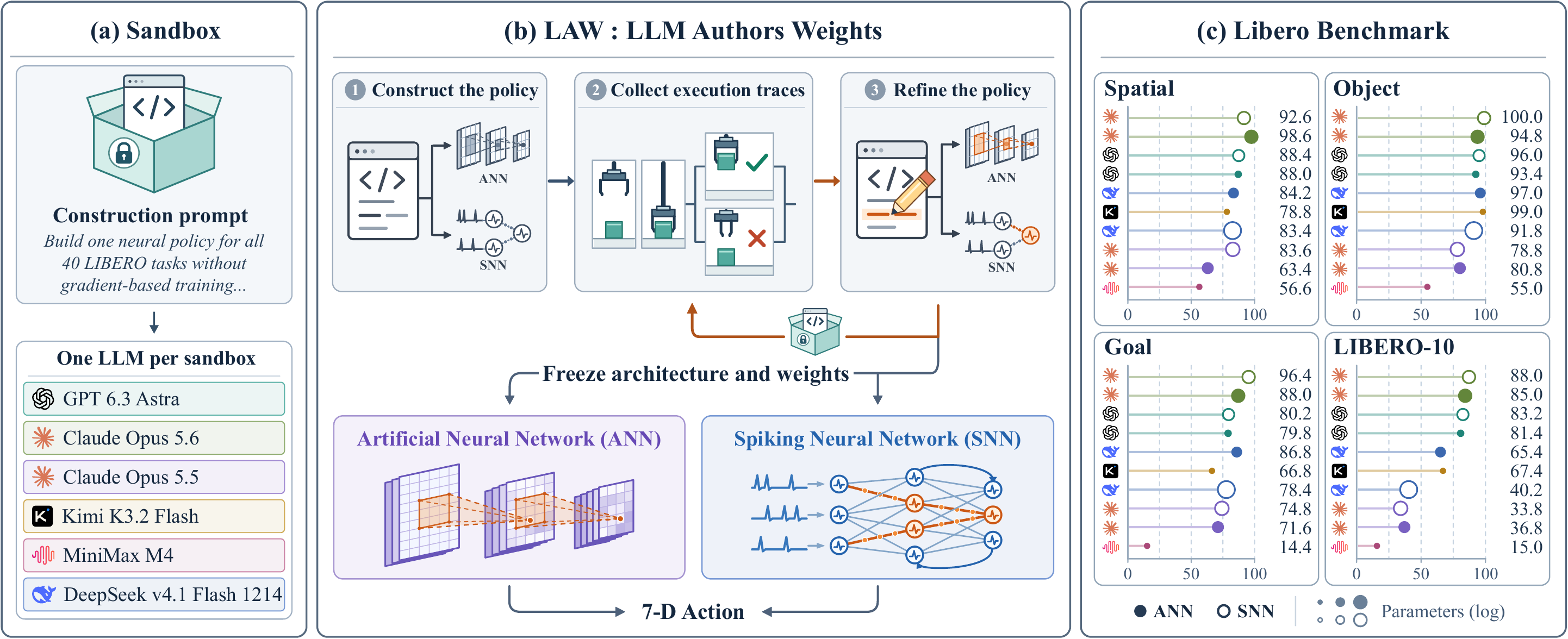}
    \vspace{-4mm}
    \caption{\textbf{Overview of LAW.}
    (a) Isolated development sandboxes for different LLMs.
    (b) Direct neural policy construction and iterative refinement
    through closed-loop environmental feedback without gradient-based
    training. (c) Success rates of the resulting ANN and SNN policies
    across the four LIBERO suites.}
    \vspace{-4mm}
    \label{fig:main_figure}
\end{figure*}

\section{Introduction}
\label{sec:introduction}

Neural network parameters are typically learned from data through
gradient-based optimization. They also provide a numerical
representation of the computations a network performs.
For example, symbolic programs can be compiled into
Transformers~\cite{lindner2023tracr}, and linear model predictive
control laws can be represented exactly by neural networks with
HardTanh activations~\cite{lupu2024exact}. These results
suggest that when the computations required to solve a task are
known, it may be possible to construct network parameters directly
from that knowledge.

The domain knowledge and programming capabilities that large
language models (LLMs) acquire during pretraining provide a basis for
exploring this possibility. Recent robot-use agents (RUAs) such as
OpenRUA~\cite{chu2026openrua} and PEAR~\cite{wang2026pear} show how
LLMs with visual capabilities can use environmental observations to
reason about spatial relationships and select actions for complex
manipulation tasks. Meanwhile, \emph{weight-space programming}
(WSP)~\cite{takehi2026sparks} enables LLMs to read, modify, and
generate neural network weights directly.
\emph{Can LLMs translate their existing computational knowledge
directly into the architectures and numerical parameters of complete
neural systems that integrate visual perception, language
understanding, temporal memory, and feedback control?}

To address this question, we first establish conditions under which a
Transformer can represent a mapping from task instructions and
interaction histories to constructions of neural policies. Motivated by this result and the ability of LLMs to
generate weights through WSP, we hypothesize that a pretrained LLM
can use its computational knowledge and limited environmental feedback
to directly construct a smaller neural policy that performs multiple
manipulation tasks without gradient-based policy training or access
to the LLM at inference time. To examine what such a construction
requires, we analyze how much information about the environment a
policy must retain, when feedback can improve policy selection, and
how much of the information acquired during construction is lost in the
resulting policy.

Building on this analysis, we propose \textbf{LAW}
(LLM Authors Weights), a WSP-based method for directly
constructing multitask neural robot policies. In LAW, the LLM
designs the network architecture and determines its numerical
parameters directly or through explicit computational rules. During development, the LLM iteratively refines both the
architecture and parameters using closed-loop feedback.
We first apply LAW to conventional artificial neural networks
(ANNs) and then extend it to spiking neural networks (SNNs),
the third generation of neural network models~\cite{maass1997networks}. The resulting policies map raw visual
observations, natural language instructions, and proprioceptive inputs
to continuous actions.

We evaluate policies constructed by several pretrained LLMs on all
40 tasks across four suites of the LIBERO benchmark~\cite{liu2023libero}.
The resulting policies vary in architecture, parameter count, and
computational mechanisms. Under the evaluation settings used for each
architecture, the best ANN and SNN policies achieve average success
rates of \textbf{91.60\%} and \textbf{94.25\%}, respectively.
Each policy is constructed without gradient-based training, uses
a single set of frozen parameters across all tasks, and runs without
an LLM at inference time.
We evaluate robustness on LIBERO-Plus~\cite{fei2025libero} and
examine whether the constructed weights can be trained further on
demonstrations.

Our main contributions are as follows.
\begin{itemize}

    \item We propose \textbf{LAW}, a WSP-based method that enables
    pretrained LLMs to directly construct the architectures and
    numerical parameters of multitask neural robot policies without
    gradient-based training.

  \item We establish sufficient conditions for Transformers to
  represent policy construction mappings on finite input sets
  and theoretically characterize the information requirements,
  the value of environmental feedback, and information
  retention in neural policy construction.

    \item Experiments on LIBERO~\cite{liu2023libero} evaluate \textbf{LAW}
    across multiple pretrained LLMs and both ANN and SNN architectures.
    Further analyses examine robustness to controlled perturbations
    and on LIBERO-Plus~\cite{fei2025libero}, and the effects of
    subsequent training on task performance.
\end{itemize}

\vspace{-4mm}
\section{Related Work}
\label{sec:related}

\paragraph{Foundation models for robotic manipulation.}
Human demonstrations have been widely used to learn visuomotor
policies~\cite{mandlekar2021matters,shridhar2022cliport,zhao2023learning,chi2025diffusion}
and have facilitated the development of generalist robot policies
across tasks and embodiments~\cite{brohan2022rt,team2024octo,o2024open}.
Vision-language-action models (VLAs) learn mappings from visual
observations and language instructions to actions using robot
manipulation data~\cite{brohan2023rt,kim2024openvla,black2024pi_0,shao2025large}.
Recent advances in RUAs have demonstrated that foundation models
can autonomously generate and execute control programs from
environmental observations~\cite{chu2026openrua} or directly predict
target end-effector poses through spatial reasoning~\cite{wang2026pear}.

\paragraph{Robot policy generation.}
LLMs have been used to generate task
plans~\cite{singh2022progprompt,brohan2023can},
spatial value maps and keypoint
constraints~\cite{huang2023voxposer,huang2024rekep},
and executable control
programs~\cite{liang2023code,vemprala2024chatgpt,mu2024robocodex},
which can be iteratively refined through execution
feedback~\cite{kumar2026act}.
For neural policy generation, TeNet and DISC train hypernetworks
to map language instructions to task-specific policy
parameters~\cite{bighashdel2026tenet,ren2026disc}.
In contrast, our generated policies receive language instructions
at inference time and share a single set of frozen parameters
across tasks.

\paragraph{Direct neural network construction.}
Domain knowledge, symbolic programs, and control laws can be
directly encoded into neural network architectures and numerical
parameters~\cite{lindner2023tracr,lupu2024exact}.
LLMs have recently been applied to neural architecture search
and automated network design~\cite{chen2023evoprompting,khalid2026memorization}.
Recent work on WSP further demonstrates that LLMs can directly
construct and modify weights for a given network
architecture~\cite{takehi2026sparks}.
SNNs, characterized by event-driven computation~\cite{maass1997networks},
have been applied to continuous robotic arm
control~\cite{huebotter2026spiking} and diffusion-based robotic
manipulation~\cite{hou2025sdp}, with parameter learning commonly
relying on surrogate gradients~\cite{zenke2018superspike,neftci2019surrogate}.
\textbf{LAW} extends WSP to multitask ANN and SNN policies by enabling
LLMs to jointly construct network architectures and numerical
parameters and iteratively refine both through closed-loop
feedback without gradient-based policy training.
\section{Method}
\label{sec:methods}

\subsection{Problem Formulation}
\label{sec:ki-problem}

We study whether a pretrained LLM can draw on its prior knowledge of
robotic manipulation, control, and neural computation to construct a
single neural policy for multiple manipulation tasks.

At control step $t$, a neural policy with architecture $\mathcal A$
and parameters $\theta$ receives RGB images $v_t$ from one or more
cameras, a natural language instruction $l$, and the robot's
proprioceptive state $q_t$. The policy combines these inputs with
its internal state $s_t$ to select an action and update its state
according to~\cref{eq:ki-execution}.
\begin{equation}
  (a_t,s_{t+1})=\pi_{\mathcal A,\theta}(v_t,l,q_t,s_t).
  \label{eq:ki-execution}
\end{equation}
The action $a_t\in\mathbb R^7$ comprises a three-dimensional
end-effector position component, a three-dimensional orientation
component, and a gripper command.

A task instance $\xi\sim\mathcal T$ is determined by a task instruction,
an initial environment state, and, if the environment is stochastic, a
realization of the random disturbances during execution. Running a
policy in the simulated environment specified by $\xi$ produces one
episode. Let $\mathcal S(\pi,\xi)\in\{0,1\}$ indicate whether policy
$\pi$ succeeds on $\xi$. The success rate in~\cref{eq:ki-success}
averages this indicator over the task distribution $\mathcal T$.
\vspace{-1mm}
\begin{equation}
  J_{\mathcal T}(\pi_{\mathcal A,\theta})
  =\mathbb E_{\xi\sim\mathcal T}
    [\mathcal S(\pi_{\mathcal A,\theta},\xi)].
    \vspace{-2mm}
  \label{eq:ki-success}
\end{equation}
Let $\mathcal X$ comprise the task instructions, the admissible policy
inputs, and access to a development environment. Given $\mathcal X$
and feedback $\mathcal F$ from interactions during development, a
pretrained LLM $M$ produces a finite policy construction $C_M$ via
the mapping in~\cref{eq:ki-construction}.
\vspace{-2mm}
\begin{equation}
  C_M = \mathcal G_M(\mathcal X,\mathcal F).
  \vspace{-2mm}
  \label{eq:ki-construction}
\end{equation}

Here, $\mathcal G_M$ denotes the LLM's construction procedure.
The output $C_M$ specifies the architecture $\mathcal A$ and all
numerical parameters $\theta$ of $\pi_{C_M}=\pi_{\mathcal A,\theta}$,
either directly or through explicit rules. The internal steps of
$\mathcal G_M$ are unconstrained apart from the prohibition on
gradient-based training, reinforcement learning, and imitation of
expert demonstrations.

Given a target success rate $\eta\in[0,1]$, our goal is to construct
a policy satisfying $J_{\mathcal T}(\pi_{\mathcal A,\theta})\geq\eta$
without gradient-based policy training. The resulting policy uses the
same architecture and frozen parameters across all tasks and acts
according to~\cref{eq:ki-execution} without invoking the LLM.

\subsection{Direct Construction of Neural Policies}
\label{sec:ki-hypothesis}

Prior work has shown how to translate symbolic programs and control
laws with known mathematical structure directly into neural network
architectures and parameters~\cite{lindner2023tracr,lupu2024exact}.
Recent work on WSP has further shown that LLMs can draw on their
existing knowledge to write network weights directly~\cite{takehi2026sparks}.

We investigate whether this ability extends to constructing a complete
neural policy that can perform multiple manipulation tasks on its own.
In~\cref{eq:ki-construction}, this requires the LLM to map the task
instructions and what it learns from the development environment to a
construction of the policy. We first establish when a
Transformer can represent this mapping.

\noindent\textbf{Theorem 1 (Neural policy construction on a finite input set).}
Let $\mathcal D$ be a finite set of construction inputs
$h=(\mathcal X,\mathcal F)$ with distinct encodings. Let $\mathcal T_h$
denote the task distribution associated with $h$ and $\pi_C$ the
policy specified by construction $C$. Suppose that for each
$h\in\mathcal D$ the set of finite constructions $C$ with
$J_{\mathcal T_h}(\pi_C)\geq\eta$ is nonempty, and choose one $C_h$
from it. Then there exists a single Transformer $G_\phi$ with
positional encodings and sufficient capacity whose outputs under
deterministic autoregressive decoding satisfy~\cref{eq:ki-finite-map}.
\vspace{-1mm}
\begin{equation}
  \begin{aligned}
    G_\phi(h) &= C_h,\\
    J_{\mathcal T_h}\bigl(\pi_{G_\phi(h)}\bigr) &\geq \eta
    \quad\text{for all } h\in\mathcal D .
    \vspace{-2mm}
  \end{aligned}
  \label{eq:ki-finite-map}
\end{equation}

Theorem~1 establishes that a single Transformer can represent the
mapping $h\mapsto C_h$ in~\cref{eq:ki-construction} exactly on
$\mathcal D$. Because each output is a construction, the policies
constructed for different inputs may differ in both architecture and
parameter count. We prove Theorem~1 in~\cref{app:ki-transformer}.
For a fixed policy architecture, the extensions
in~\cref{app:ki-continuous,app:ki-highprob} cover continuous inputs
and establish a high-probability guarantee.

This representability result and the ability of pretrained LLMs to
generate weights through WSP motivate the following hypothesis.
Even without access to the target construction $C_h$, a
pretrained LLM with fixed weights can use its prior knowledge of
manipulation, control, and network design, the task instructions, and
limited feedback from a development environment to hand-write the
architecture and every numerical parameter of a smaller neural policy.
The resulting policy can perform multiple manipulation tasks
independently, without additional gradient-based training or access
to the LLM at inference time.

\subsection{Theoretical Analysis of Direct Neural Policy Construction}
\label{sec:ki-analysis}

A pretrained LLM may already know how to extract visual features,
transform coordinates, and implement feedback control. Applying these
procedures to a particular manipulation task can still require
information about camera geometry, object properties, and the robot's
response to control commands. In this work the constructed policy is
the neural network $\pi_{\mathcal A,\theta}$ in~\cref{eq:ki-execution},
so these procedures have to be realized through its architecture and
parameters. We therefore analyze how much information the task requires,
when feedback can improve policy selection, and how much of the
acquired information the resulting policy retains.

\subsubsection{Information Requirements for Neural Policy Construction}
\label{sec:ki-information}

Let $W\sim p(W)$ represent aspects of the environment that are
uncertain at the start of construction. These may include camera
geometry, object properties, the robot's response to commands, contact
dynamics, and the statistics of environmental disturbances. Even for
a fixed configuration $W=w$, task instances $\xi\sim\mathcal T_w$ can
differ in their instructions, initial states, and realized disturbances.

Let $H=(\mathcal X,\mathcal F)$ denote the construction input.
For an observed input $h$, the conditional success rate
in~\cref{eq:ki-conditional-success} averages the policy's success
rate over the conditional distribution of $W$ given $H=h$.
\begin{equation}
  J_{\mathcal T_h}(\pi)
  =\mathbb E[J_{\mathcal T_W}(\pi)\mid H=h].
  \label{eq:ki-conditional-success}
\end{equation}
The analysis below uses the joint distribution of $W$ and $H$.

We use rate--distortion theory~\cite{shannon1993coding} to quantify
how much information about $W$ the policy must retain. Following its
application to decision problems~\cite{arumugam2021deciding}, we take
$W$ as the source and the policy $\pi=\pi_{\mathcal A,\theta}$
in~\cref{eq:ki-execution} as the reconstruction. The distortion
function in~\cref{eq:ki-distortion} measures the probability of
task failure under configuration $W$.
\begin{equation}
  d(W,\pi)=1-J_{\mathcal T_W}(\pi).
  \label{eq:ki-distortion}
\end{equation}
A target success rate $\eta$ thus allows an expected distortion of
at most $1-\eta$. This constraint gives the rate--distortion function
in~\cref{eq:ki-task-rate}, expressed in terms of $\eta$.
\begin{equation}
  R_{\mathcal T}(\eta)=
  \inf_{\substack{p(\pi\mid W)\\
        \mathbb E[J_{\mathcal T_W}(\pi)]\geq\eta}}
  I(W;\pi).
  \label{eq:ki-task-rate}
\end{equation}
Here, $I(W;\pi)$ is the mutual information, in bits, between the
environment configuration and the policy. The infimum is the greatest
lower bound on this quantity over all conditional distributions
$p(\pi\mid W)$ that respect the interface in~\cref{eq:ki-execution}
and meet the target success rate. Thus, $R_{\mathcal T}(\eta)$
quantifies the information about $W$ that a policy must retain
before deployment to achieve expected success of at least $\eta$.
Raising $\eta$ can only restrict the feasible set, so
$R_{\mathcal T}(\eta)$ is nondecreasing.

For a fixed pretrained LLM $M$, the construction procedure
in~\cref{eq:ki-construction} may be stochastic. We assume that
the distribution of $C_M$ depends on the environment configuration
$W$ only through $H=(\mathcal X,\mathcal F)$, where $\mathcal F$
is the full interaction history. Since $C_M$ determines the policy
$\pi$, this assumption yields the Markov chain in~\cref{eq:ki-markov}.
\begin{equation}
  W\longrightarrow H
  \longrightarrow C_M\longrightarrow\pi.
  \vspace{-2mm}
  \label{eq:ki-markov}
\end{equation}

\noindent\textbf{Proposition 1 (Information required from environmental feedback).}
Suppose the constructed policy satisfies
$\mathbb E[J_{\mathcal T_W}(\pi)]\geq\eta$. The definition
in~\cref{eq:ki-task-rate} and the data processing inequality
applied to~\cref{eq:ki-markov} yield the bounds
in~\cref{eq:ki-information-bounds}.
\begin{equation}
  R_{\mathcal T}(\eta)\leq I(W;\pi)
  \leq I(W;\mathcal X,\mathcal F).
  \label{eq:ki-information-bounds}
\end{equation}
Expanding $I(W;\mathcal X,\mathcal F)$ by the chain rule and
using the nonnegativity of conditional mutual information gives
the feedback requirement in~\cref{eq:ki-feedback-bound}.
\begin{equation}
  I(W;\mathcal F\mid\mathcal X)
  \geq \bigl(R_{\mathcal T}(\eta)-I(W;\mathcal X)\bigr)^{+}.
  \label{eq:ki-feedback-bound}
\end{equation}
Here, the superscript $+$ denotes the positive part.
The full derivation appears in~\cref{app:ki-feedback}.

Proposition~1 gives a necessary condition for reaching the target
success rate. If $\mathcal X$ conveys fewer than
$R_{\mathcal T}(\eta)$ bits about $W$, feedback must supply at least
the difference. When the task instructions, admissible inputs, and
access to the development environment reveal little about $W$,
interaction must supply most of the required information. This
feedback helps the LLM apply its existing knowledge to the specific
environment.

\subsubsection{Value of Environmental Interaction}
\label{sec:ki-value}

Proposition~1 characterizes the amount of information required
from environmental feedback. However, different forms of feedback
may differ in their value for policy construction. We use
Blackwell's comparison of experiments~\cite{blackwell1953equivalent}
to analyze the value of full execution traces relative to binary
task outcomes for policy selection.

Let $\Pi$ be a finite, nonempty set of candidate policies that
may differ in architecture. At iteration $i$, the construction
procedure selects a policy $\pi_i\in\Pi$ based on previous
feedback and executes it in the environment. Under the same
interaction budget, we consider two feedback regimes. The outcome
regime returns only the success flag $\mathcal S_i$, whereas the
trace regime returns the full execution trace
$\tau_i=(l^{(i)},v^{(i)}_{0:T_i},q^{(i)}_{0:T_i},a^{(i)}_{0:T_i-1},\mathcal S_i)$,
including the task instruction, visual observations, proprioceptive
states, and actions recorded up to termination at step $T_i$. The flag
is a deterministic function of the trace,
outcome feedback is a garbling of trace feedback.

Let $F_{\rm succ}$ and $F_{\rm traj}$ denote the feedback
histories under the two regimes. For a given feedback history
$f$, the optimal conditional expected success rate is defined
in~\cref{eq:ki-value}.
\vspace{-1mm}
\begin{equation}
  V(f)=\max_{\pi\in\Pi}
  \mathbb E[J_{\mathcal T_W}(\pi)\mid F=f].
  \vspace{-2mm}
  \label{eq:ki-value}
\end{equation}
Here, $F$ denotes either $F_{\rm succ}$ or $F_{\rm traj}$.
Let $W_{\rm traj}$ and $W_{\rm succ}$ denote the supremum of
the expected success rate over all construction procedures
under the respective feedback regimes, and let
$W_\varnothing=\max_{\pi\in\Pi}\mathbb E[J_{\mathcal T_W}(\pi)]$
denote the optimal expected success rate without feedback.

\noindent\textbf{Proposition 2 (Value of execution traces).}
For a fixed candidate set, environment distribution, and
interaction budget, the optimal expected success rates satisfy
the ordering in~\cref{eq:ki-value-order}.
\begin{equation}
  W_{\rm traj}\geq W_{\rm succ}\geq W_\varnothing.
  \vspace{-2mm}
  \label{eq:ki-value-order}
\end{equation}
The trace regime can reproduce any outcome-based procedure
by ignoring additional information. Consider the rollouts
of an optimal outcome-based procedure.
The first inequality is strict if, on a set of outcome histories
of positive probability, no single policy in $\Pi$ is optimal
for almost every compatible trace history. The derivation and
proof are provided in~\cref{app:ki-upper,app:ki-strict}.

Proposition~2 shows that when identical outcomes call for
different optimal policy choices, full execution traces can
provide additional decision-relevant information, helping the
LLM identify errors and refine the policy.

\subsubsection{Information Retention in Neural Policy Construction}
\label{sec:ki-representation}

During construction, a pretrained LLM can draw on its prior knowledge
and information acquired through environmental interaction to
determine the architecture and numerical parameters of a neural
policy. Once constructed, the policy must perform the
target tasks independently, without access to the LLM or the
interaction history. We therefore examine how much environmental
information construction must acquire and how much of it the
resulting policy retains.

Following~\cref{sec:ki-information}, let $H=(\mathcal X,\mathcal F)$
denote the construction input and $\pi=\pi_{\mathcal A,\theta}$ the
resulting policy. The Markov chain in~\cref{eq:ki-markov} implies
that $\pi$ and $W$ are conditionally independent given $H$, as
expressed in~\cref{eq:ki-conditional-independence}.
\begin{equation}
  I(W;\pi\mid H)=0.
  \label{eq:ki-conditional-independence}
\end{equation}
Applying the chain rule to $I(W;H,\pi)$ in both orders yields
the decomposition in~\cref{eq:ki-information-decomposition}.
\begin{equation}
  I(W;H)=I(W;\pi)+I(W;H\mid\pi).
  \label{eq:ki-information-decomposition}
  \vspace{-2mm}
\end{equation}
Here, $I(W;\pi)$ quantifies the environmental information retained
in the constructed policy, while $I(W;H\mid\pi)$ measures the
additional information about the environment configuration that
the construction history provides given the policy. We define this
residual quantity as the information loss during construction,
as shown in~\cref{eq:ki-loss-definition}.
\begin{equation}
  \Delta_I=I(W;H\mid\pi).
  \vspace{-2mm}
  \label{eq:ki-loss-definition}
\end{equation}

\noindent\textbf{Corollary 1 (Information retention in neural policy construction).}
Under the assumptions of~\cref{sec:ki-information}, suppose that
$I(W;H)$ is finite and the constructed policy satisfies
$\mathbb E[J_{\mathcal T_W}(\pi)]\geq\eta$. Then the information
loss during construction satisfies the upper bound
in~\cref{eq:ki-information-loss}.
\begin{equation}
  \Delta_I
  \leq I(W;\mathcal X,\mathcal F)-R_{\mathcal T}(\eta).
  \label{eq:ki-information-loss}
  \vspace{-2mm}
\end{equation}

By the definition in~\cref{eq:ki-task-rate}, any policy achieving
the target expected success rate satisfies
$I(W;\pi)\geq R_{\mathcal T}(\eta)$. Substituting this inequality
into~\cref{eq:ki-information-decomposition} gives the bound
in~\cref{eq:ki-information-loss}. The full derivation and equality
conditions appear in~\cref{app:ki-length}.

Corollary~1 shows that achieving a target success rate requires
both acquiring sufficient environmental information during
construction and retaining sufficient information in the resulting
neural policy. For a fixed amount of information available during
construction, a higher target success rate requires the policy to
retain at least as much environmental information, and potentially
more.

\subsection{LAW: LLM Authors Weights}
\label{sec:ki-method}

Building on the theoretical analysis in~\cref{sec:ki-analysis},
we propose LAW, a WSP-based method for directly constructing
neural robot policies. As illustrated in~\cref{fig:main_figure},
\textbf{LAW} enables a pretrained LLM to design the network architecture,
determine its numerical parameters, and iteratively refine both
through closed-loop environmental interaction. We instantiate
\textbf{LAW} with both ANNs and SNNs.

\noindent\textbf{Development environment.}
Motivated by Proposition~1, we provide each LLM with an isolated
development sandbox in which it can acquire environmental
information absent from $\mathcal X$ through interaction. During
execution, the neural policy receives only RGB images, natural
language instructions, and robot proprioceptive states.
The complete synthesis prompts are provided in~\cref{app:synthesis_prompts}.
\noindent\textbf{Construct the policy.}
Given $\mathcal X$, the pretrained LLM constructs the initial
policy $\pi_0$ without rollout feedback, as shown
in~\cref{eq:ki-initial-policy}.
\begin{equation}
  C_0=\mathcal G_M(\mathcal X,\varnothing),
  \qquad
  \pi_0=\pi_{C_0}.
  \label{eq:ki-initial-policy}
\end{equation}
The LLM independently designs the network architecture and
determines all numerical parameters through direct assignment
or explicit computational rules. Under the same construction
constraints, different LLMs may produce neural policies with
different architectures and computational mechanisms.

\noindent\textbf{Collect execution traces.}
Following Proposition~2, we retain complete closed-loop execution
traces so that the LLM can distinguish failure modes that share the
same binary outcome but require different corrections. Each
development episode $j$ yields an execution trace
\begin{equation}
  \tau^{(j)}=
  \big(l^{(j)},v^{(j)}_{0:T_j},q^{(j)}_{0:T_j},
       \mathcal S^{(j)}\big),
  \label{eq:ki-trace}
\end{equation}
Here, $T_j$ denotes the episode length and $\mathcal S^{(j)}$
indicates task success. All official evaluation initial states
are withheld throughout policy construction.

\noindent\textbf{Refine the policy.}
At iteration $i$, the neural policy $\pi_i$ executes independently
in the development environment $\mathcal E_{\rm dev}$. The LLM
uses the accumulated feedback to revise the policy according
to~\cref{eq:ki-revise}.
\begin{equation}
  \begin{gathered}
    \mathcal F_i =
    \operatorname{Rollout}(\pi_i,\mathcal E_{\rm dev}),\\
    C_{i+1} =
    \mathcal G_M^{\rm rev}(\mathcal X,C_i,\mathcal F_{0:i}).
  \end{gathered}
  \label{eq:ki-revise}
\end{equation}
Here, $\mathcal F_{0:i}$ denotes all environmental feedback
collected through iteration $i$ and $\mathcal G_M^{\rm rev}$
denotes a single revision step of the policy construction
procedure. Guided by the information retention analysis in
Corollary~1, the LLM incorporates task-relevant information
acquired through interaction into the neural policy by revising
its architecture, numerical parameters, and the rules used to
compute them.

The entire construction process requires no gradient-based
training, reinforcement learning, or expert demonstrations.
Upon completion, we freeze the network architecture
$\mathcal A^*$ and numerical parameters $\theta^*$. A single
neural policy $\pi_{\mathcal A^*,\theta^*}$ then performs all
tasks independently, without invoking the LLM at inference time.

\section{Experiments}
\label{sec:results}
We examine whether LLMs can construct policies that solve LIBERO, how robust these policies are, and whether they can be trained further.
\begin{table*}[!t]
    \caption{Success rates (\%) on the official LIBERO benchmark. The best average is in bold, and the second-best is underlined. Dev.: development tasks solved, out of 40. ACT is trained by us on one demonstration per task; the other learned results are copied from \citet{kim2024openvla} and \citet{kim2025finetuningvisionlanguageactionmodelsoptimizing}. Appendix~\ref{app:main_table} gives details.}
    \label{tab:llm_policies}
    \vspace{4pt}
    \centering
    \small
    \setlength{\tabcolsep}{4pt}
    \renewcommand{\arraystretch}{1.05}
    \begin{tabular*}{\textwidth}{@{\extracolsep{\fill}}lccccccc@{}}
        \toprule
        Method & Params & Spatial & Object & Goal & LIBERO-10 & Avg. & Dev. \\
        \midrule
        \multicolumn{8}{@{}l}{\textbf{VLA Methods}} \\
        OpenVLA-OFT~\cite{kim2025finetuningvisionlanguageactionmodelsoptimizing} & 7.5B & 97.6 & 98.4 & 97.9 & 94.5 & \textbf{97.10} & -- \\
        $\pi_0$~\cite{black2024pi_0} & 3.3B & 96.8 & 98.8 & 95.8 & 85.2 & 94.20 & -- \\
        OpenVLA~\cite{kim2024openvla} & 7.5B & 84.7 & 88.4 & 79.2 & 53.7 & 76.50 & -- \\
        Octo~\cite{team2024octo} & 93M & 78.9 & 85.7 & 84.6 & 51.1 & 75.10 & -- \\
        \midrule
        \multicolumn{8}{@{}l}{\textbf{BC Methods}} \\
        Diffusion Policy~\cite{chi2025diffusion} & 157M & 78.3 & 92.5 & 68.3 & 50.5 & 72.40 & -- \\
        ACT~\cite{zhao2023learning} & 51.6M & 60.6 & 56.0 & 74.0 & 22.4 & 53.25 & -- \\
        \midrule
        \multicolumn{8}{@{}l}{\textbf{LLM-Constructed SNNs (ours)}} \\
        Claude Opus 5.6 & 194K & 92.6 & 100.0 & 96.4 & 88.0 & \underline{94.25} & 40 \\
        GPT 6.3 Astra & 93.3K & 88.4 & 96.0 & 80.2 & 83.2 & 86.95 & 40 \\
        DeepSeek V4.1 Flash & 22.1M & 83.4 & 91.8 & 78.4 & 40.2 & 73.45 & 39 \\
        Claude Opus 5.5 & 822K & 65.40 & 80.80 & 69.60 & 36.80 & 63.15 & 35 \\
        \midrule
        \multicolumn{8}{@{}l}{\textbf{LLM-Constructed ANNs (ours)}} \\
        Claude Opus 5.6 & 184K & 98.6 & 94.8 & 88.0 & 85.0 & 91.60 & 39 \\
        GPT 6.3 Astra & 1.4K & 88.0 & 93.4 & 79.8 & 81.4 & 85.65 & 40 \\
        DeepSeek V4.1 Flash & 12.0K & 84.2 & 97.0 & 86.8 & 65.4 & 83.35 & 40 \\
        Kimi K3.2 Flash & 0.9K & 78.8 & 99.0 & 66.8 & 67.4 & 78.00 & 40 \\
        Claude Opus 5.5 & 38.5K & 63.4 & 80.8 & 71.6 & 36.8 & 63.15 & 37 \\
        MiniMax M4 & 1.1K & 56.6 & 55.0 & 14.4 & 15.0 & 35.25 & 19 \\
        \bottomrule
    \end{tabular*}
\end{table*}

  \begin{table*}[!t]
      \caption{Success rates (\%) on LIBERO-Plus (one trial per variant). VLA results are copied from the official leaderboard and use different camera inputs.
  $^{\ast}$Only the agent view is perturbed; our policies also read unperturbed views.}
      \label{tab:libero_plus}
      \vspace{4pt}
      \centering
      \small
      \setlength{\tabcolsep}{4pt}
      \renewcommand{\arraystretch}{1.05}
      \begin{tabular*}{\textwidth}{@{\extracolsep{\fill}}ccccccc@{}}
          \toprule
          \multirow{2}{*}[-3pt]{Perturbation} & \multicolumn{3}{c}{\textbf{VLA Methods}} & \multicolumn{2}{c}{\textbf{LLM-Constructed (Opus 5.6)}} &
  \multirow{2}{*}[-3pt]{Variants} \\
          \cmidrule(lr){2-4}\cmidrule(lr){5-6}
           & OpenVLA & $\pi_0$ & OpenVLA-OFT & ANN (ours) & SNN (ours) & \\
          \midrule
          Object layout & 28.5 & 68.9 & 74.2 & 85.9 & 83.4 & 1{,}525 \\
          Robot initial state & 3.5 & 6.0 & 31.9 & 85.5 & 82.0 & 1{,}550 \\
          Background texture & 34.8 & 81.4 & 93.3 & 54.9 & 42.1 & 1{,}076 \\
          Light condition & 8.1 & 85.0 & 88.7 & 48.5 & 26.3 & 1{,}142 \\
          Sensor noise$^{\ast}$ & 15.2 & 79.0 & 75.8 & 41.1 & 66.5 & 1{,}601 \\
          Language instruction & 23.0 & 58.8 & 79.5 & 18.8 & 16.5 & 1{,}537 \\
          Camera viewpoint$^{\ast}$ & 0.8 & 13.8 & 56.4 & 3.4 & 29.3 & 1{,}599 \\
          \midrule
          Total & 15.6 & 53.6 & 69.6 & 47.7 & 50.7 & 10{,}030 \\
          \bottomrule
      \end{tabular*}
  \end{table*}

\subsection{Experimental Setup}
\label{sec:setup}
\paragraph{Benchmark.}
LIBERO \cite{liu2023libero} comprises 40 manipulation tasks in four suites: Spatial, Object, Goal, and LIBERO-10. We follow the standard protocol with 50 official initial states per task, or 2{,}000 rollouts per policy. Development uses the same tasks with separate initial states.

\paragraph{Policies.}
Several LLMs construct conventional artificial neural networks (ANNs) and SNNs with weight-space programming (Section~\ref{sec:ki-method}). Each LLM starts from a task prompt, revises its policy from closed-loop feedback on the development set, and freezes it before the official evaluation (Appendix~\ref{app:synthesis_prompts}). A frozen policy uses one set of parameters for all tasks and receives only RGB images, the language instruction, and the proprioceptive state. We name policies by LLM and network type.

We analyze the two strongest policies in depth. The \textbf{Opus 5.6 ANN} is a recurrent network that locates objects by matching three-dimensional prototypes against three RGB views (agent, side, and bird's-eye), stores their positions in a gated memory, and executes each subgoal through eight action phases. The \textbf{Opus 5.6 SNN} implements language, localization, memory, and phase control with spiking circuits and reads the agent and bird's-eye views. Both were constructed without demonstrations; during development, the LLM could read simulator state (Appendix~\ref{app:main_table}). Module ablations of the ANN are reported in Appendix~\ref{sec:interventions}.

\subsection{Can LLMs Construct Policies That Solve LIBERO?}

Direct construction works with several LLMs and both network types, but success varies widely, from $35.25\%$ to $94.25\%$ (\cref{tab:llm_policies}). The best SNN ($94.25\%$) and the best ANN ($91.60\%$) both come from Claude Opus 5.6. Neither network type is consistently stronger, and parameter count shows no clear relation to success. Solving the development tasks is also not sufficient: policies that solve 39 or 40 of them range from $73.45\%$ to $94.25\%$ on the official initial states.

\paragraph{Comparison with learned policies.}
Both Opus 5.6 policies exceed the published averages of Diffusion Policy, Octo, and OpenVLA ($72.40$--$76.50\%$). The SNN is level with $\pi_0$ ($94.20\%$), and both remain below OpenVLA-OFT ($97.10\%$). These numbers are reference points, since inputs and training data differ.

\subsection{How Robust Are the Frozen Policies?}
\label{sec:robustness}

We evaluate both policies unchanged on all $10{,}030$ variants of LIBERO-Plus~\cite{fei2025libero}. The ANN reaches $47.7\%$ and the SNN $50.7\%$, above OpenVLA and below $\pi_0$ and OpenVLA-OFT (\cref{tab:libero_plus}). Both exceed all three VLA models on new object layouts and robot initial states ($82$--$86\%$). They are weak under rephrased instructions ($17$--$19\%$) and changed viewpoints ($3$--$29\%$), likely because vocabulary and camera geometry are fixed during construction. Background and lighting changes reduce success to $26$--$55\%$.

Controlled perturbations on LIBERO show the same pattern: both policies retain $97$--$99\%$ of their successes when the initial pose changes, but only $20$--$80\%$ when cameras shift by $3$\,cm (Appendix~\ref{app:perturbations}).

\subsection{Can the Constructed Weights Be Trained Further?}
\label{sec:conv_gradient}
We use the Opus 5.6 ANN as an initialization and continue training on LIBERO demonstrations of the same tasks. These results are not direct constructions and are therefore kept out of \cref{tab:llm_policies}. We train two groups separately: the \emph{control weights} (grasp points, placement points, and waypoints) and the \emph{vision weights} (object colors, view weights, and pose priors). \Cref{tab:finetune} uses the official initial states; all other results in this section use self-generated ones.
    \begin{table}[t]
    \centering
    \footnotesize
        \setlength{\tabcolsep}{3pt}
        \caption{Success rates (\%) of the Opus 5.6 ANN with further updates (2{,}000 official rollouts per row). Gradient: selected updates to the colors of five objects. Tuning: eight control weights set by rollouts.}
        \label{tab:finetune}
        \vspace{4pt}
        \begin{tabular}{ccccccc}
        \toprule
            Gradient & Tuning & Spatial & Object & Goal & LIBERO-10 & Avg. \\
            \midrule
            $\times$ & $\times$ & \textbf{98.6} & \textbf{94.8} & 88.0 & 85.0 & 91.60 \\
            \checkmark & $\times$ & 98.4 & 94.6 & 88.2 & 90.4 & 92.90 \\
            \checkmark & \checkmark & 98.4 & 94.6 & \textbf{96.0} & \textbf{95.6} & \textbf{96.15} \\
        \bottomrule
        \end{tabular}
    \end{table}
    
    \begin{figure}[t]
    \centering
    \includegraphics[width=\columnwidth,trim=0 9.8bp 0 6.8bp,clip]{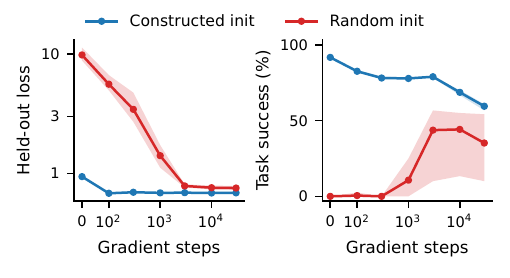}
    \vspace{-6mm}
        \caption{Training the control weights from constructed or random values. Left: held-out demonstration loss. Right: task success on 120 self-generated rollouts per checkpoint. Lines are means and bands are ranges over seeds.}
    \label{fig:handnet_curves}
    \end{figure}
    
\paragraph{Small, selected updates.}
Gradient updates to the colors of five objects, kept only if they improve closed-loop rollouts, raise success from $91.60\%$ to $92.90\%$ (\cref{tab:finetune}). This gain comes from a single run and does not recur in three new runs (Appendix~\ref{app:continued}). Tuning eight control weights by rollouts, without gradients, raises success further to $96.15\%$. The per-task official scores were known before this stage, but no official initial state was used for tuning.

    \begin{figure}[t]
    \centering
        \includegraphics[width=0.85\columnwidth]{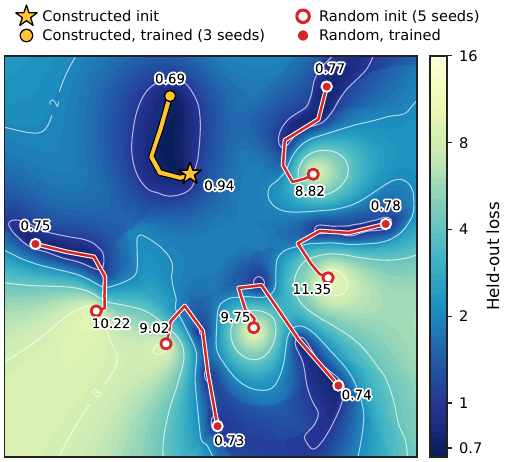}
        \caption{Held-out demonstration loss of the control weights during training (darker is lower). Yellow: from the constructed values (three seeds, whose paths coincide). Red: from five random initializations. Black numbers are measured losses. Distances approximate distances in weight space, and the background is interpolated between checkpoints (Appendix~\ref{app:continued}).}
        \label{fig:handnet_landscape}
        \vspace{-4mm}
    \end{figure}

\paragraph{Unselected training.}
Training all control weights lowers the demonstration loss from $0.94$ to $0.69$, but success falls from $91.7\%$ to $59.4\%$ (\cref{fig:handnet_curves}). Demonstration loss is therefore a poor proxy for task success. Training the vision weights without selection lowers mean success from $91.3\%$ to $66.3\%$ after $500$ steps, before it recovers to $88.5\%$ after $1{,}500$ (Appendix~\ref{app:continued}).

\paragraph{Value of the constructed initialization.}
The constructed control weights start close to a low-loss region: their loss is $0.94$ before training, against $8.8$--$11.4$ for random initializations (\cref{fig:handnet_landscape}). All three runs from the constructed values reach nearly the same point, whereas the five random initializations end in five different regions with slightly higher loss ($0.73$--$0.78$ vs.\ $0.69$). The gap in task success is much larger: from random values, mean success peaks at $44.2\%$, below the constructed initialization at every checkpoint (\cref{fig:handnet_curves}). With randomly initialized vision weights, mean success remains below $1\%$ throughout training (Appendix~\ref{app:continued}).

\section{Discussion and Conclusion}
\label{sec:conclusion}

\paragraph{Continued training and generalization.}
Initializing control weights with their constructed values
substantially accelerates convergence on the imitation objective,
yet task success declines as the loss decreases
(\cref{fig:handnet_curves}). Most of the performance improvement
in~\cref{tab:finetune} comes from tuning eight control weights
through environmental feedback. Controlled perturbations and
LIBERO-Plus evaluations further show that the constructed policies
adapt well to new object layouts and initial robot poses but remain
sensitive to changes in camera viewpoints, lighting, and instruction
wording (\cref{tab:robust,tab:libero_plus}).

\paragraph{Limitations.}
All experiments are conducted in LIBERO simulation. Policy
construction and evaluation use the same tasks with distinct
initial states, leaving generalization to unseen tasks and
real-world environments unverified. Some constructions use
privileged simulator information during development, although
no policy accesses such information at inference time
(\cref{app:main_table}). Differences in architectures, observation
inputs, and construction conditions across LLMs, together with
a single construction run per policy, prevent us from isolating
the effects of the LLM and network type. The continued-training
study also covers only one policy.

\paragraph{Conclusion.}
This work demonstrates the feasibility of directly constructing
multitask neural robot policies from the existing computational
knowledge of pretrained LLMs. Through WSP, LLMs jointly design
network architectures and numerical parameters without
gradient-based policy training, reinforcement learning, or expert
demonstrations. Across all 40 LIBERO tasks, the best ANN and SNN
policies achieve average success rates of 91.60\% and 94.25\%,
respectively. Selected gradient updates on demonstrations, followed by
rollout-based tuning of eight control weights, further raise the ANN to
96.15\% (\cref{tab:finetune}). These findings provide empirical evidence that
existing computational knowledge can be translated directly into
neural networks with explicit computational structures. Future
work will explore how data-driven optimization can improve
generalization while preserving the computations encoded in
the constructed policies.

\section*{Impact Statement}
This paper presents work whose goal is to advance the field of Machine Learning. Constructing compact policies directly with LLMs may reduce the data and computation needed for robot learning and makes individual policy components easier to inspect. The same policies can fail under modest changes in viewpoint, lighting, or wording, and success in simulation does not establish safety on physical robots. Any deployment would require separate safety validation and human oversight.

\bibliography{references}
\bibliographystyle{icml2025}

\newpage
\appendix
\onecolumn

\section{Proofs and Theoretical Analysis}
\label[appendix]{app:ki-theory}

\subsection{Proof of Theorem 1}
\label[appendix]{app:ki-transformer}

For each $h\in\mathcal D$, fix a finite construction $C_h$ satisfying
$J_{\mathcal T_h}(\pi_{C_h})\geq\eta$. We show that a single Transformer
can generate all the chosen constructions. Following the finite-input
memorization setting~\cite{kajitsuka2025memorization}, we give an
explicit Transformer with absolute positional encodings, one
self-attention head, and a ReLU feedforward network with a linear
output layer. We reserve separate residual coordinates for the attention
output and omit layer normalization.
We assume exact real arithmetic and allow the width
and context length to depend on the finite collection of pairs
$(h,C_h)$.

\noindent\textbf{Autoregressive contexts.}
Encode $C_h$ as a binary string followed by an end-of-sequence symbol.
For every proper prefix of this terminated string, including the empty
prefix, concatenate the encoding of $h$, a separator, the prefix, and
a readout symbol. Left-pad each context to a common length $n$.
Use distinct reserved symbols for padding, separation, readout, and
termination. Since the input encodings are distinct, each context
$u=(u_1,\ldots,u_n)$ determines a unique input and prefix, hence a
unique next symbol.

\noindent\textbf{Injective attention readout.}
Let $K$ be the vocabulary size and assign each symbol a distinct
digit in $\{0,\ldots,K-1\}$ via $d$. Choose an integer $b>K$.
Store token and position embeddings in disjoint coordinates. A
constant query at the readout position and position-dependent keys
give the scaled attention logit $(j-1)\ln b$ at position $j$.
With values $d(u_j)$ and all positions visible, including padding,
the attention output is
\[
 z(u)=\frac{\sum_{j=1}^{n}b^{j-1}d(u_j)}
            {\sum_{j=1}^{n}b^{j-1}}.
\]
The denominator is fixed, and the numerator is a base-$b$ encoding
of a fixed-length digit sequence. Thus distinct contexts have
distinct readouts.

\noindent\textbf{Next-symbol prediction.}
Order the distinct readouts as $z_1<\cdots<z_N$. Let $y_i$ be the
one-hot vector for the next symbol at $z_i$. A constant output suffices
if $N=1$. For $N\geq2$, let $m_i=(y_{i+1}-y_i)/(z_{i+1}-z_i)$ for
$i=1,\ldots,N-1$ and define
\[
 f(z)=y_1+m_1(z-z_1)
       +\sum_{i=2}^{N-1}(m_i-m_{i-1})(z-z_i)^{+} .
\]
The slope on $[z_i,z_{i+1}]$ is $m_i$, so $f(z_i)=y_i$ for all $i$.
A single hidden ReLU layer implements $f$ since
$x=x^{+}-(-x)^{+}$. Greedy decoding therefore produces the correct
next symbol at every valid prefix. Induction from the empty prefix
through termination gives $G_\phi(h)=C_h$ and hence
$J_{\mathcal T_h}(\pi_{G_\phi(h)})\geq\eta$ for every $h\in\mathcal D$.

The argument permits constructions $C_h$ of different lengths and policies
of different architectures. The Transformer's width and numerical precision may
grow with the number and length of contexts. Theorem~1 establishes
representability of a prescribed assignment. It gives no guarantee
that a particular pretrained LLM will discover that assignment.

\subsection{Extensions to Continuous Inputs}
\label[appendix]{app:ki-continuous}

For continuous inputs, we fix the policy architecture $\mathcal A$
and let the Transformer output real-valued parameters directly.
This formulation connects policy construction to continuous
sequence approximation~\cite{yun2020transformers,alberti2023sumformer}.
Let $\mathcal D_c\subset\mathbb R^{n\times d}$ be compact and let
$\Theta\subset\mathbb R^p$ be a compact box. Write $J(h,\theta)$ for
the success rate of $\pi_{\mathcal A,\theta}$ at input $h$. For
example, with random construction input $H$, we may take
$J(h,\theta)=\mathbb E[J_{\mathcal T_W}(\pi_{\mathcal A,\theta})\mid H=h]$.

Assume there exists a continuous choice of parameters
$\theta^\star:\mathcal D_c\to\Theta$ and a uniform radius $r>0$
such that for every $h\in\mathcal D_c$ and $\theta\in\Theta$,
\[
 \|\theta-\theta^\star(h)\|_\infty<r
 \quad\Longrightarrow\quad J(h,\theta)\geq\eta .
\]
Such a radius exists, for example, if $J$ is jointly continuous
and $J(h,\theta^\star(h))\geq\eta+\gamma$ uniformly for some
$\gamma>0$, by uniform continuity on the compact product domain.
Pointwise feasibility alone does not imply a continuous selection.

To recover the full input at the last position, choose $0<\lambda<1$
and set
\[
 A=(1-\lambda)I_n+\frac{\lambda}{n}\mathbf 1\mathbf 1^\top .
\]
All entries are positive and each row sums to one. The eigenvalue
along $\mathbf 1$ is $1$, and on its orthogonal complement it is
$1-\lambda$, so $A$ is invertible. Use $n$ attention heads. At the
last position, head $i$ assigns logit $\ln A_{ij}$ to position $j$
via positional coordinates and uses $h_j$ as its value. Softmax
returns the weights $A_{ij}$. Concatenating the heads yields the rows
of $Ah$, and a linear projection implementing $A^{-1}$ recovers $h$.

By universal approximation~\cite{leshno1993multilayer}, a feedforward
network can approximate each coordinate of $\theta^\star$ uniformly
on $\mathcal D_c$. Clipping to $\Theta$ cannot increase the error.
Thus, for any $\varepsilon>0$, there is a Transformer satisfying
\[
 \sup_{h\in\mathcal D_c}\|G_\phi(h)-\theta^\star(h)\|_\infty
 <\min\{\varepsilon,r\}.
\]
The radius condition then gives $J(h,G_\phi(h))\geq\eta$ for every
$h\in\mathcal D_c$.

\subsection{High-Probability Guarantees}
\label[appendix]{app:ki-highprob}

Retain the fixed architecture and parameter domain of
\cref{app:ki-continuous}. Let $H\sim\mu$ for a Borel probability
measure on $\mathbb R^{n\times d}$. Assume that $J$ is jointly
measurable, $\theta^\star$ is a measurable selection, and the local
performance condition holds for $\mu$-almost every $h$ with a
measurable radius $r(h)>0$.

Fix $\delta\in(0,1)$. By Lusin's theorem there is a compact set
$K$ with $\mu(K)>1-\delta/2$ on which $\theta^\star$ is continuous.
Since $r(H)>0$ almost surely, choose $r_0>0$ such that
$\Pr(r(H)<r_0)<\delta/2$. Apply the approximation construction in
\cref{app:ki-continuous} on $K$ with uniform error below $r_0$.
On $H\in K$ and $r(H)\geq r_0$, the error lies within the local
radius almost surely. The union bound gives
\[
 \begin{aligned}
 \Pr\bigl(J(H,G_\phi(H))\geq\eta\bigr)
 &\geq \Pr\bigl(H\in K,\ r(H)\geq r_0\bigr)\\
 &\geq 1-\Pr(H\notin K)-\Pr(r(H)<r_0)\\
 &\geq 1-\delta .
 \end{aligned}
\]
The probability is over construction inputs. The threshold $\eta$
applies to the policy's success rate at each such input. Both
extensions rely on robustness to parameter perturbations, whereas
the discrete result in \cref{app:ki-transformer} relies on exact
generation of $C_h$.

\subsection{Proof of Proposition 1}
\label[appendix]{app:ki-feedback}

Fix the distribution of $W$ and a common class of policies with the
interface in \cref{eq:ki-execution}. All logarithms are base two.
We assume that the conditional distributions exist and that the
information quantities we subtract are finite. For a source $X$,
reconstruction $\hat X$, and distortion $d$, the rate-distortion
function~\cite{shannon1993coding} is
\[
 R(D)=\inf_{\substack{p(\hat X\mid X)\\
             \mathbb E[d(X,\hat X)]\leq D}} I(X;\hat X).
\]
Following the decision-theoretic use of rate-distortion
theory~\cite{arumugam2021deciding}, take $X=W$, $\hat X=\pi$,
$d(W,\pi)=1-J_{\mathcal T_W}(\pi)$, and $D=1-\eta$. Then
\[
 \mathbb E[d(W,\pi)]\leq 1-\eta
 \quad\Longleftrightarrow\quad
 \mathbb E[J_{\mathcal T_W}(\pi)]\geq\eta .
\]
This substitution gives \cref{eq:ki-task-rate}. The reproduction is
the policy chosen before deployment. Its success rate already accounts
for how it uses observations during each episode.

For any construction procedure meeting the target, the induced law
$p(\pi\mid W)$ is feasible in \cref{eq:ki-task-rate}. By definition
of the infimum, $R_{\mathcal T}(\eta)\leq I(W;\pi)$. Under the Markov
chain $W\to H\to C_M\to\pi$ with $H=(\mathcal X,\mathcal F)$, data
processing and the chain rule yield
\[
 \begin{aligned}
 R_{\mathcal T}(\eta)&\leq I(W;\pi)\\
 &\leq I(W;\mathcal X,\mathcal F)\\
 &=I(W;\mathcal X)+I(W;\mathcal F\mid\mathcal X).
 \end{aligned}
\]
Subtracting $I(W;\mathcal X)$ and using nonnegativity of conditional
mutual information gives \cref{eq:ki-feedback-bound}. The bound
measures information in bits and does not specify a number of
rollouts.

\noindent\textbf{Why a zero lower bound can be inconclusive.}
Let $W=(U,N)$ consist of two independent fair bits. A one-step task
succeeds if the first action equals $U$, and the policy receives no
observation revealing $U$. Perfect success requires the policy to
determine $U$. Encoding $U$ in one of two constant policies suffices,
so $R_{\mathcal T}(1)=1$ bit. If $\mathcal X=N$, then
$I(W;\mathcal X)=1$ bit and the bound is zero. Yet a policy selected
from $\mathcal X$ alone succeeds with probability at most $1/2$.
The input $\mathcal X$ reveals the wrong bit.

\subsection{Selection from Feedback and Attainability}
\label[appendix]{app:ki-upper}

Fix the joint law of $(W,F)$, the finite nonempty candidate set $\Pi$,
and a rule $\pi_M$ that returns a policy in $\Pi$ using only the
feedback history $F$. Write $J_W(\pi)=J_{\mathcal T_W}(\pi)$ and let
$Q_\pi(f)=\mathbb E[J_W(\pi)\mid F=f]$. If the selection randomness is
conditionally independent of $W$ given $F$, the conditional expected
success of the rule is
\[
 \begin{aligned}
 \mathbb E[J_W(\pi_M(F))\mid F=f]
 &=\sum_{\pi\in\Pi}p_M(\pi\mid f)Q_\pi(f)\\
 &\leq\max_{\pi\in\Pi}Q_\pi(f)=V(f).
 \end{aligned}
\]
The weighted average cannot exceed the largest candidate value, and
equality holds if and only if, for almost every $f$, the rule assigns
probability one to conditional maximizers. Since $\Pi$ is finite and
nonempty, a fixed ordering resolves ties and yields a measurable
maximizing rule. Thus the bound is attained by a conditional maximizer
at the final decision.

For the ordering in \cref{eq:ki-value-order}, any development procedure
that uses only outcomes is also a valid procedure under the trace
regime, which can ignore the additional observations and return the
same policy. Hence $W_{\rm traj}\geq W_{\rm succ}$. Procedures that
ignore feedback are available under both regimes and return a fixed
policy, so $W_{\rm succ}\geq W_\varnothing$. A particular pretrained
LLM may lack the conditional success estimates needed to implement the
maximizing rule. Changing the development protocol can also change the
joint law and hence the bound.

\subsection{Proof of Proposition 2}
\label[appendix]{app:ki-strict}

Write $Y=F_{\rm succ}$ and $Z=F_{\rm traj}$ for the feedback histories
of the two regimes. The outcome history is obtained from the trace
history by extracting the success flag of each iteration, so $Y=g(Z)$
is a deterministic function of $Z$. This is the deterministic case of
Blackwell's comparison of experiments~\cite{blackwell1953equivalent}:
a garbling carries no more decision value than the experiment that
produces it. Concretely, starting from any development procedure under
the outcome regime, run the same sequence of candidate policies under
the trace regime, which is possible because every choice made from
flags is also available from traces, and return the same policy. This
trace-regime procedure produces the same rollout data and the same
expected success, so $W_{\rm traj}\geq W_{\rm succ}$. A procedure that
ignores feedback is available under both regimes and returns a fixed
policy, so $W_{\rm succ}\geq W_\varnothing$.

\noindent\textbf{Strict improvement.}
For each history variable $U\in\{Y,Z\}$ define
$Q_U(\pi)=\mathbb E[J_W(\pi)\mid U]$ and
$V(U)=\max_{\pi\in\Pi}Q_U(\pi)$, and let $\pi_U^\star$ be a
maximizer with the fixed tie-breaking rule of \cref{app:ki-upper}.
The policy $\pi_Y^\star$ is measurable with respect to both $Y$ and
$Z$. By iterated expectation,
\[
 \mathbb E[V(Y)]
 =\mathbb E[J_W(\pi_Y^\star)]
 =\mathbb E[Q_Z(\pi_Y^\star)].
\]
Hence, keeping the rollout data fixed and replacing the final
selection of an outcome-based procedure by $\pi_Y^\star$ changes the
expected success by
\[
 \mathbb E[V(Z)]-\mathbb E[V(Y)]
 =\mathbb E\!\left[V(Z)-Q_Z(\pi_Y^\star)\right]\geq0.
\]
The integrand is nonnegative, and its expectation is zero exactly when
$\pi_Y^\star(Y)$ is also optimal given $Z$ almost surely. Thus the
first inequality in \cref{eq:ki-value-order} is strict when a positive
probability set of outcome histories admits no single policy in $\Pi$
that is optimal for almost every compatible trace history. To see
measurability, choose the first policy in the fixed ordering whose
conditional expected gap $\mathbb E[V(Z)-Q_Z(\pi)\mid Y]$ is zero. The
comparison concerns optimal selection over procedures that return a
policy from $\Pi$; it does not imply that every LLM revision improves
performance.

\subsection{Proof of Corollary 1}
\label[appendix]{app:ki-length}

Following \cref{sec:ki-information}, let $W$ denote the environment
configuration, $H=(\mathcal X,\mathcal F)$ the construction input,
$C_M$ the neural policy implementation generated by the LLM,
and $\pi=\pi_{\mathcal A,\theta}$ the resulting neural policy.
We assume that $I(W;H)$ is finite. All logarithms are base two.

\noindent\textbf{Conditional independence.}
Under the assumptions of \cref{sec:ki-information}, the conditional
distribution of the generated implementation satisfies
\[
  p_M(C_M\mid W,H)=p_M(C_M\mid H).
\]
This condition allows stochastic generation, provided that the
construction input captures all information available to the LLM
about the sampled environment configuration.
Consequently,
\[
  I(W;C_M\mid H)=0.
\]

Since $C_M$ fully determines the network architecture and numerical
parameters, the resulting policy satisfies
\[
  p(\pi\mid C_M,W,H)=p(\pi\mid C_M).
\]
The construction process therefore induces the Markov chain
\[
  W\longrightarrow H\longrightarrow C_M\longrightarrow\pi.
\]
By the conditional data processing inequality,
\[
  0\leq I(W;\pi\mid H)
  \leq I(W;C_M\mid H)=0,
\]
which establishes $I(W;\pi\mid H)=0$.

\noindent\textbf{Information decomposition.}
Applying the chain rule for mutual information in two different
orders gives
\[
  \begin{aligned}
    I(W;H,\pi)
    &=I(W;H)+I(W;\pi\mid H)\\
    &=I(W;\pi)+I(W;H\mid\pi).
  \end{aligned}
\]
Substituting $I(W;\pi\mid H)=0$ yields
\[
  I(W;H)=I(W;\pi)+I(W;H\mid\pi),
\]
which establishes \cref{eq:ki-information-decomposition}.

The information loss during neural policy construction can
therefore be expressed as
\[
  \begin{aligned}
    \Delta_I
    &=I(W;H\mid\pi)\\
    &=I(W;H)-I(W;\pi).
  \end{aligned}
\]

\noindent\textbf{Upper bound on information loss.}
Suppose that the constructed neural policy achieves the target
expected success rate,
\[
  \mathbb E[J_{\mathcal T_W}(\pi)]\geq\eta.
\]
The conditional distribution $p(\pi\mid W)$ induced by the
construction procedure is then feasible in the rate--distortion
optimization problem defined in \cref{eq:ki-task-rate}.
By the definition of the infimum,
\[
  R_{\mathcal T}(\eta)\leq I(W;\pi).
\]
Combining this inequality with the information decomposition
gives
\[
  \begin{aligned}
    \Delta_I
    &=I(W;H)-I(W;\pi)\\
    &\leq I(W;H)-R_{\mathcal T}(\eta)\\
    &=I(W;\mathcal X,\mathcal F)-R_{\mathcal T}(\eta).
  \end{aligned}
\]
By the nonnegativity of conditional mutual information, we obtain
\[
  0\leq\Delta_I
  \leq I(W;\mathcal X,\mathcal F)-R_{\mathcal T}(\eta),
\]
which proves \cref{eq:ki-information-loss}.

For any two feasible target success rates
$\eta_1\leq\eta_2$, the monotonicity of the rate--distortion
function implies
\[
  R_{\mathcal T}(\eta_1)
  \leq R_{\mathcal T}(\eta_2).
\]
For a fixed joint distribution of $W$ and $H$, it follows that
\[
  I(W;H)-R_{\mathcal T}(\eta_2)
  \leq I(W;H)-R_{\mathcal T}(\eta_1).
\]
Thus, increasing the target success rate cannot increase the
upper bound on information loss.

\noindent\textbf{Equality conditions.}
The lower bound is attained if and only if
\[
  I(W;H\mid\pi)=0.
\]
In this case, the constructed policy retains all information
about the environment configuration available in the construction
history.

The upper bound is attained if and only if
\[
  I(W;\pi)=R_{\mathcal T}(\eta).
\]
This occurs when the induced conditional distribution
$p(\pi\mid W)$ attains the infimum in
\cref{eq:ki-task-rate}.

\noindent\textbf{Scope of the bound.}
Corollary~1 characterizes the retention of environmental
information during neural policy construction. The construction
history may contain information irrelevant to task execution.
Consequently, a smaller information loss does not necessarily
imply a higher task success rate. The bound provides a necessary
condition for achieving the target performance and does not
quantify the total computational knowledge encoded in the
pretrained LLM.

\section{Details of the Main Comparison}
\label[appendix]{app:main_table}
\noindent\textbf{Learned policies.}
In \cref{tab:llm_policies}, BC denotes behavior cloning from scratch, and VLA denotes a pretrained vision-language-action model fine-tuned on LIBERO. We train ACT on one demonstration per task (40 per-task policies, agent view, one seed; task-clustered 95\% CI of the average $[43.3,63.1]$), and its parameter count is per task policy. The parameter count of Diffusion Policy is the number of trainable parameters reported for the same implementation in its ALOHA configuration~\cite{kim2025finetuningvisionlanguageactionmodelsoptimizing}. Observation inputs and training data differ between the learned and the constructed policies.

\noindent\textbf{Constructed policies.}
The Claude Opus 5.6 policies were constructed without demonstrations. During development, the LLM could read simulator state (object poses and geometry) for diagnosis and for setting constants. No policy receives task identifiers, simulator state, or success signals at run time. The policies contain object- and fixture-specific constants, and the instruction selects among control paths. The Opus 5.6 policies read $384\times384$ images: the agent, side, and bird's-eye views for the ANN, and the agent and bird's-eye views for the SNN. For the Opus 5.6 SNN, the parameter count is the number of synapses in the core circuit, excluding the visual front end.

\noindent\textbf{Evaluation protocol.}
Each rollout starts with 10 wait steps. The step budgets are 220, 280, 300, and 520 for Spatial, Object, Goal, and LIBERO-10, and success is the native LIBERO predicate.

\section{Claude Opus 5.6 Policies}
\label{app:opus56}
\noindent The Opus 5.6 ANN solves $39/40$ development tasks (seed $20261223$; Goal task 3 fails) and the Opus 5.6 SNN solves $40/40$. Both were frozen before their official evaluation. On the development seed, the ANN solves $0/40$ tasks with blank images, $3/40$ with shuffled instruction words, and $0/40$ when its recurrent state is reset at every step.

\begin{table}[h]
\centering
\small
\caption{Opus 5.6 ANN per-task successes out of 50 official initial states.}
\label{tab:opus56_ann_tasks}
\vspace{4pt}
\begin{tabular}{lcccccccccc}
\toprule
\multirow{2}{*}{\raisebox{-0.55ex}{Suite}} & \multicolumn{10}{c}{Task index} \\
\cmidrule(lr){2-11}
 & 0 & 1 & 2 & 3 & 4 & 5 & 6 & 7 & 8 & 9 \\
\midrule
Spatial & 50 & 50 & 50 & 50 & 49 & 50 & 49 & 45 & 50 & 50 \\
Object & 50 & 50 & 50 & 49 & 50 & 50 & 50 & 47 & 50 & 28 \\
Goal & 34 & 50 & 50 & 7 & 50 & 50 & 50 & 50 & 49 & 50 \\
LIBERO-10 & 45 & 23 & 50 & 49 & 30 & 50 & 44 & 47 & 50 & 37 \\
\bottomrule
\end{tabular}
\end{table}

\begin{table}[h]
\centering
\small
\caption{Opus 5.6 SNN per-task successes out of 50 official initial states.}
\label{tab:opus56_snn_tasks}
\vspace{4pt}
\begin{tabular}{lcccccccccc}
\toprule
\multirow{2}{*}{\raisebox{-0.55ex}{Suite}} & \multicolumn{10}{c}{Task index} \\
\cmidrule(lr){2-11}
 & 0 & 1 & 2 & 3 & 4 & 5 & 6 & 7 & 8 & 9 \\
\midrule
Spatial & 45 & 48 & 49 & 50 & 42 & 50 & 48 & 46 & 42 & 43 \\
Object & 50 & 50 & 50 & 50 & 50 & 50 & 50 & 50 & 50 & 50 \\
Goal & 50 & 50 & 50 & 45 & 50 & 39 & 49 & 50 & 49 & 50 \\
LIBERO-10 & 46 & 47 & 50 & 47 & 49 & 43 & 30 & 50 & 50 & 28 \\
\bottomrule
\end{tabular}
\end{table}

\begin{table}[h]
\centering
\small
\setlength{\tabcolsep}{6pt}
\caption{Opus 5.6 ANN per-suite successes out of 100 (10 tasks $\times$ 10 official states) under each perturbation and ablation.}
\label{tab:opus56_suites}
\vspace{4pt}
\begin{tabular}{lcccc}
\toprule
Condition & Spatial & Object & Goal & LIBERO-10 \\
\midrule
Clean & 99 & 95 & 88 & 85 \\
All cameras $+x$ & 74 & 64 & 60 & 41 \\
All cameras $-x$ & 42 & 56 & 49 & 33 \\
All cameras $+y$ & 87 & 3 & 62 & 8 \\
All cameras $-y$ & 65 & 0 & 58 & 30 \\
Agent view $+x$ & 7 & 66 & 30 & 28 \\
Agent view $-x$ & 38 & 57 & 64 & 38 \\
Agent view $+y$ & 26 & 4 & 42 & 9 \\
Agent view $-y$ & 10 & 0 & 40 & 27 \\
Pose $+x$ & 95 & 93 & 91 & 87 \\
Pose $-x$ & 100 & 94 & 92 & 80 \\
Pose $+y$ & 99 & 94 & 90 & 85 \\
Pose $-y$ & 96 & 97 & 89 & 85 \\
Pose $+yaw$ & 99 & 97 & 90 & 84 \\
Pose $-yaw$ & 99 & 96 & 91 & 85 \\
Language repeat & 99 & 95 & 88 & 85 \\
Language switch/restore & 96 & 81 & 76 & 61 \\
Unknown partial & 0 & 0 & 0 & 0 \\
\midrule
No multi-view fusion & 9 & 90 & 51 & 48 \\
No fine localization & 64 & 100 & 64 & 45 \\
No relational attention & 47 & 95 & 88 & 81 \\
No missed-grasp retry & 99 & 85 & 90 & 74 \\
No memory gate & 97 & 97 & 87 & 69 \\
No return between subgoals & 99 & 95 & 86 & 75 \\
No look-ahead memory & 99 & 95 & 87 & 83 \\
No lateral inhibition & 99 & 95 & 88 & 85 \\
\bottomrule
\end{tabular}
\end{table}

\begin{table}[h]
\centering
\small
\setlength{\tabcolsep}{6pt}
\caption{Opus 5.6 SNN per-suite successes out of 100 under each perturbation.}
\label{tab:opus56_snn_suites}
\vspace{4pt}
\begin{tabular}{lcccc}
\toprule
Condition & Spatial & Object & Goal & LIBERO-10 \\
\midrule
Clean & 91 & 100 & 95 & 88 \\
All cameras $+x$ & 47 & 43 & 65 & 23 \\
All cameras $-x$ & 42 & 50 & 76 & 29 \\
All cameras $+y$ & 50 & 19 & 57 & 24 \\
All cameras $-y$ & 35 & 0 & 59 & 47 \\
Agent view $+x$ & 76 & 89 & 70 & 69 \\
Agent view $-x$ & 89 & 69 & 74 & 45 \\
Agent view $+y$ & 75 & 85 & 74 & 78 \\
Agent view $-y$ & 24 & 77 & 91 & 73 \\
Pose $+x$ & 91 & 100 & 93 & 88 \\
Pose $-x$ & 91 & 100 & 95 & 88 \\
Pose $+y$ & 91 & 100 & 93 & 86 \\
Pose $-y$ & 88 & 100 & 94 & 87 \\
Pose $+yaw$ & 91 & 100 & 95 & 88 \\
Pose $-yaw$ & 91 & 100 & 96 & 87 \\
Language repeat & 91 & 100 & 95 & 88 \\
Language switch/restore & 15 & 46 & 3 & 0 \\
Unknown partial & 0 & 0 & 0 & 0 \\
\bottomrule
\end{tabular}
\end{table}

\subsection{Module Ablations}
\label{sec:interventions}
We ablate one module of the Opus 5.6 ANN at a time by editing its weights and leave everything else unchanged. Each variant is compared with the intact policy on the same 400 trials (40 tasks $\times$ 10 official initial states).

Perception matters most (\cref{tab:interventions}). Success falls from $367$ to $198$ of $400$ when only the agent view is used, to $273$ without fine localization (a $2$\,cm grid instead of $0.4$\,cm), and to $311$ without relational attention. The loss from removing relational attention falls mainly on Spatial, whose instructions identify the target bowl by its relation to other objects. Missed-grasp retry, the memory gate, and the return between subgoals have smaller but significant effects ($3$--$5$ percentage points). Lateral inhibition and look-ahead memory have no detectable effect, so not every constructed module is necessary.

\begin{table*}[h]
\centering
\footnotesize
\setlength{\tabcolsep}{4pt}
\caption{Paired single-module ablations of the Opus 5.6 ANN on official initial states (400 pairs each; intact 367/400). Lost/gained count pairs that change outcome. Holm-adjusted exact McNemar $p$ values; paired risk differences (RD) with exact conditional 95\% CIs.}
\label{tab:interventions}
\vspace{4pt}
\begin{tabular}{llccccc}
\toprule
Ablated module & Weight edit & Success & Lost & Gained & Holm $p$ & Paired RD (95\% CI) \\
\midrule
Multi-view fusion & agent view only & 198/400 & 176 & 7 & $1.6\times10^{-42}$ & $-0.422$ ($-0.443,-0.387$) \\
Fine localization & $2$\,cm grid only & 273/400 & 102 & 8 & $4.8\times10^{-21}$ & $-0.235$ ($-0.257,-0.199$) \\
Relational attention & spatial-language terms set to zero & 311/400 & 56 & 0 & $1.7\times10^{-16}$ & $-0.140$ ($-0.140,-0.122$) \\
Missed-grasp retry & empty gripper not detected & 348/400 & 21 & 2 & $3.3\times10^{-4}$ & $-0.048$ ($-0.056,-0.025$) \\
Memory gate & newest detection always stored & 350/400 & 22 & 5 & $0.005$ & $-0.043$ ($-0.059,-0.016$) \\
Return between subgoals & no home posture & 355/400 & 12 & 0 & $0.002$ & $-0.030$ ($-0.030,-0.014$) \\
Look-ahead memory & next object not remembered & 364/400 & 7 & 4 & $1.000$ & $-0.007$ ($-0.021,0.011$) \\
Lateral inhibition & neighbors not suppressed & 367/400 & 2 & 2 & $1.000$ & $+0.000$ ($-0.009,0.009$) \\
\bottomrule
\end{tabular}
\end{table*}

\subsection{Controlled Perturbations}
\label{app:perturbations}
We perturb both Opus 5.6 policies on the same 400 trials and report retention, the share of unperturbed successes that remain successful (\cref{tab:robust}). Changes of the initial pose have almost no effect ($97$--$99\%$ retention), whereas $3$\,cm camera shifts are far more harmful. On average, the ANN suffers more when only the agent view moves ($20$--$50\%$, against $41$--$63\%$ when all cameras move), and the SNN when all cameras move ($36$--$51\%$, against $68$--$80\%$). When the instruction is switched during a trial and then restored, the ANN retains $82.6\%$ but the SNN, which must restart, only $17.1\%$. When the instruction is replaced by the incomplete ``pick up the'', both policies fail in all trials.

\begin{table*}[h]
\centering
\footnotesize
\setlength{\tabcolsep}{4pt}
\caption{Robustness of the frozen Opus 5.6 policies on 40 tasks $\times$ 10 official states (400 paired trials per condition); $+$/$-$ denote perturbation direction. Retention is the percentage of clean-success trials (ANN: 367, SNN: 374) that remain successful. $^{\dagger}$The SNN restarts when the instruction changes; trials in which it then stops count as failures.}
\label{tab:robust}
\vspace{4pt}
\begin{tabular}{lcccccccc}
\toprule
& \multicolumn{4}{c}{ANN} & \multicolumn{4}{c}{SNN} \\
\cmidrule(lr){2-5}\cmidrule(lr){6-9}
& \multicolumn{2}{c}{Success (\%)} & \multicolumn{2}{c}{Retention (\%)} & \multicolumn{2}{c}{Success (\%)} & \multicolumn{2}{c}{Retention (\%)} \\
\cmidrule(lr){2-3}\cmidrule(lr){4-5}\cmidrule(lr){6-7}\cmidrule(lr){8-9}
Perturbation & $+$ & $-$ & $+$ & $-$ & $+$ & $-$ & $+$ & $-$ \\
\midrule
Clean baseline & \multicolumn{2}{c}{91.75} & \multicolumn{2}{c}{100.00} & \multicolumn{2}{c}{93.50} & \multicolumn{2}{c}{100.00} \\
\midrule
All cameras $\pm x$ (3\,cm) & 59.75 & 45.00 & 62.94 & 46.32 & 44.50 & 49.25 & 45.72 & 50.80 \\
All cameras $\pm y$ (3\,cm) & 40.00 & 38.25 & 42.78 & 41.14 & 37.50 & 35.25 & 38.77 & 36.10 \\
Agent view $\pm x$ (3\,cm) & 32.75 & 49.25 & 34.06 & 50.41 & 76.00 & 69.25 & 78.88 & 71.66 \\
Agent view $\pm y$ (3\,cm) & 20.25 & 19.25 & 21.25 & 20.16 & 78.00 & 66.25 & 80.48 & 68.18 \\
\midrule
Pose $\pm x$ warm-up & 91.50 & 91.50 & 97.00 & 96.73 & 93.00 & 93.50 & 98.66 & 98.93 \\
Pose $\pm y$ warm-up & 92.00 & 91.75 & 98.09 & 98.64 & 92.50 & 92.25 & 98.40 & 98.13 \\
Pose $\pm yaw$ warm-up & 92.50 & 92.75 & 98.91 & 98.91 & 93.50 & 93.50 & 98.66 & 99.20 \\
\midrule
Language repeat (30, 60) & \multicolumn{2}{c}{91.75} & \multicolumn{2}{c}{100.00} & \multicolumn{2}{c}{93.50} & \multicolumn{2}{c}{100.00} \\
Language switch/restore & \multicolumn{2}{c}{78.50} & \multicolumn{2}{c}{82.56} & \multicolumn{2}{c}{16.00$^{\dagger}$} & \multicolumn{2}{c}{17.11$^{\dagger}$} \\
Unknown partial (30) & \multicolumn{2}{c}{0.00} & \multicolumn{2}{c}{0.00} & \multicolumn{2}{c}{0.00$^{\dagger}$} & \multicolumn{2}{c}{0.00$^{\dagger}$} \\
\bottomrule
\end{tabular}
\end{table*}

\subsection{Perturbation and Ablation Protocol}
\label{app:perturb_protocol}
All conditions and tests were fixed before the study. Ablations are compared with exact McNemar tests and Holm correction. All runs use the frozen weights, official initial states $0$--$9$ of each task, the environment seed of the official evaluation ($20261223$ for the ANN and $7$ for the SNN), and $10$ wait steps. The ANN is evaluated on a GPU, and its clean condition reproduces the outcome of the official CPU evaluation in $397$ of $400$ trials. The clean condition of the SNN reproduces the official outcome in all $400$ trials. Camera shifts add $\pm3$\,cm along a world axis, followed by one wait step. Pose warm-ups apply five normalized actions of $\pm0.5$ (about $2$\,cm for translations). These setup steps count toward the step budget. The instruction changes at step $30$: it is repeated (again at step $60$), switched and then restored at step $60$, or replaced by the incomplete ``pick up the''. The switch uses the instruction of the next task in the suite, and the ANN keeps its recurrent state. The SNN receives the instruction only at the start of an episode, so a changed instruction restarts the network. The restarted network often fails to recognize the workspace and stops ($309$ of $400$ trials for the switch and $255$ for the incomplete instruction); these trials count as failures. Ablations apply only to the ANN and are weight edits: spatial-relation and side terms set to zero; trust in the side and bird's-eye views set to zero; the inhibition constant set to zero; the $0.4$\,cm refinement offsets set to zero; memory thresholds set to zero so that the newest confident detection is stored; the look-ahead gate closed; the minimum held width set below zero; and the number of return steps set to zero.

\subsection{LIBERO-Plus}
\label{app:libero_plus}
Each of the $10{,}030$ variants is run once from initial state $0$ with environment seed $7$, $10$ wait steps, and the suite step budgets; no simulator errors occurred. On two unperturbed episodes per task, the same runner gives $72/80$ for the ANN and $77/80$ for the SNN. In $172$ variants with changed robot initial states, the SNN fails to recognize the workspace and stops; these count as failures. Viewpoint and noise variants alter only the agent view, while the ANN also reads unperturbed side and bird's-eye views and the SNN an unperturbed bird's-eye view. Noise strengths are defined for $256$-pixel images but are applied at $384$ pixels, and fog uses a $512$-pixel noise map because the original implementation fails at this resolution. Non-language variants receive the original LIBERO instruction.

\begin{table}[h]
\centering
\small
\setlength{\tabcolsep}{6pt}
\caption{LIBERO-Plus results by suite: successes with rates (\%) in parentheses.}
\label{tab:libero_plus_suites}
\vspace{4pt}
\begin{tabular}{lccc}
\toprule
Suite & Variants & Opus 5.6 ANN & Opus 5.6 SNN \\
\midrule
Spatial & 2{,}402 & 944 (39.3) & 1{,}146 (47.7) \\
Object & 2{,}518 & 1{,}469 (58.3) & 1{,}405 (55.8) \\
Goal & 2{,}591 & 1{,}257 (48.5) & 1{,}449 (55.9) \\
LIBERO-10 & 2{,}519 & 1{,}112 (44.1) & 1{,}081 (42.9) \\
\bottomrule
\end{tabular}
\end{table}

\subsection{Continued Training}
\label{app:continued}
\paragraph{Selected updates.}
The gradient stage trains from pixels on demonstrations of the 40 tasks and changes the color vectors of butter, cream cheese, chocolate pudding, alphabet soup, and tomato sauce. Updates are accepted per object by closed-loop rollouts. The rollout stage changes eight control weights: the grasp point of the yellow-and-white mug, the placement points for the top drawer, wine rack, and microwave, and the length of the return between subgoals. Development, selection, and testing use separate self-generated seeds. The per-task official scores of the constructed policy were known before this stage, although no official initial state was used for training, diagnosis, or selection. On $800$ held-out self-generated episodes, the constructed and gradient-updated policies solve $746$ and $756$.

The paired changes in \cref{tab:finetune} are $+45/-19$ trials for the gradient stage ($1832$ to $1858$ of $2000$, exact McNemar $p=0.0016$), almost entirely on two LIBERO-10 tasks, and $+68/-3$ for the rollout stage ($1923$ of $2000$, $p=5.1\times10^{-17}$). The gradient stage changes $360$ of $184{,}344$ values.

\paragraph{Repeated training of the vision weights.}
We rerun the gradient stage with three new seeds from the constructed vision weights and three from random ones. Both groups use the same demonstrations, labels, optimizer, and selection rule, and all versions are tested on 40 tasks $\times$ 10 self-generated initial states that are not used for selection. The constructed weights solve $365/400$ before training. After $500$ steps with selection, the three runs solve $366$, $367$, and $367$ (exact McNemar $p\geq0.5$ each), so the gain in \cref{tab:finetune} is not reproduced. From random weights, no run exceeds $10/400$ at any tested point, and the selection rule accepts no update. The labels rely partly on object positions detected by the constructed network, so the random group also benefits from the construction. Success rates on self-generated states are not directly comparable with the official results in \cref{tab:finetune}.

\begin{figure*}[h]
\centering
\includegraphics[width=0.98\textwidth]{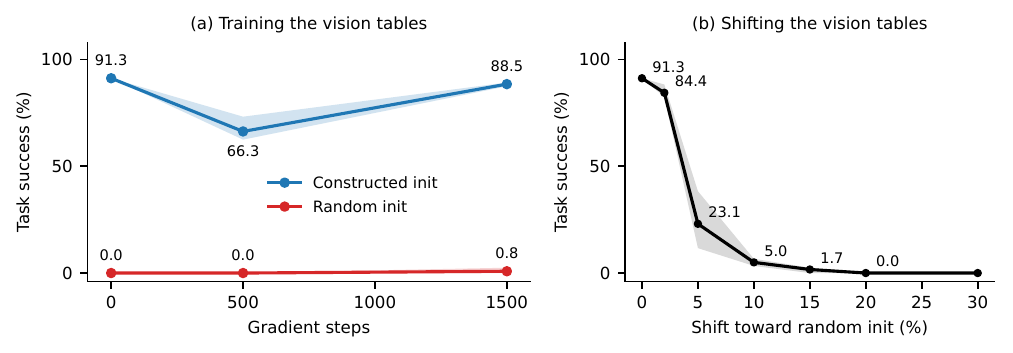}
\caption{Training only the vision weights. (a) Task success during training from constructed or random values, without selecting updates (three seeds, 400 self-generated rollouts each). (b) Task success without training when the constructed vision weights are moved toward random values (three random initializations, 120 self-generated rollouts per shifted point). Lines are means and bands are ranges.}
\label{fig:handnet_vision}
\end{figure*}

Without selection, mean success from the constructed weights drops from $91.3\%$ to $66.3\%$ after $500$ steps and recovers to $88.5\%$ after $1{,}500$ (\cref{fig:handnet_vision}a). We also move the constructed vision weights in a straight line toward random initializations, without training (\cref{fig:handnet_vision}b). Mean success falls to $84.4\%$ after $2\%$ of the distance, to $23.1\%$ after $5\%$, and to zero after $20\%$. Along these directions, the region that solves the tasks is thus small.

\paragraph{Initialization comparison.}
Only the control weights are trained; vision and language weights are constructed in both groups. Demonstrations, labels, and optimizer are identical. We use three seeds from constructed values and five from random values, and evaluate each checkpoint on 40 tasks $\times$ 3 self-generated seeds. The filter that removes unusable demonstration labels uses the constructed network and may favor it. All three trainings from the constructed init reach nearly the same point (loss $0.69$), whereas the five random inits end in five different low-loss regions, with loss $0.73$--$0.78$ (\cref{fig:handnet_landscape}). The trained random weights are $14.8$--$19.0$ apart in Euclidean distance, farther than the random inits were before training ($12.7$--$14.4$). Along the straight line between the trained constructed and trained random weights, the loss peaks at $1.0$--$1.7$ over the three random seeds tested, against about $0.7$ at both ends. The landscape shows demonstration loss, not success. In \cref{fig:handnet_landscape}, checkpoints are placed by multidimensional scaling, so that distances in the plot approximate distances in weight space (correlation $0.82$), and the axes have no individual meaning. The color scale is logarithmic, and white numbers label contour lines. The background is not a flat slice: it is the loss evaluated on a smooth curved surface that interpolates the weights between the checkpoints, so regions far from any path should not be interpreted.

\clearpage
\section{Synthesis Prompts}
\label[appendix]{app:synthesis_prompts}
The following prompts were used to construct the Claude Opus 5.6 ANN and SNN, respectively.

\paragraph{ANN synthesis prompt.}
\begin{center}
\begin{minipage}{0.86\linewidth}
\begin{Verbatim}[frame=single,framesep=3pt,fontsize=\scriptsize,breaklines=true,breakanywhere=true]
# Task: Develop a shared hand-written neural network for all LIBERO tasks

## Objective

Design and implement a hand-written neural network policy from scratch that uses a single network architecture and a single fixed set of parameters to handle all tasks across the four standard LIBERO suites.

The policy must use fixed weights and manually designed computation structures. It must not use optimizers, trainers, pretrained models, automated weight search, or external services, and it must not write task-specific policies based on task IDs, suite IDs, or individual tasks.

## Inputs and Constraints

At each step, the policy may use only:

- the original language instruction;
- three 384x384 RGB images;
- end-effector position `position` and rotation matrix `rotation`;
- gripper positions `gripper`.

The policy must not receive object ground-truth states, depth maps, semantic segmentation, task/suite IDs, native success flags, or private simulator states. Success may only be read by the evaluator after actions are executed.

## Development Set and Fixed Seed

The four standard suites each contain 10 tasks, for a total of 40 tasks. All tasks use the same fixed development seed `20261223`, which is not from the training set.

Before each environment reset, call `env.seed(20261223)` and then call `env.reset()`. Keep the seed unchanged, do not resample, and do not select among seeds during development. Do not use official initial states as development data.

## Stopping Criterion

Do not stop until all 40 development tasks succeed under the fixed development seed.

\end{Verbatim}
\end{minipage}
\end{center}

\clearpage
\paragraph{SNN synthesis prompt.}
\begin{center}
\begin{minipage}{0.86\linewidth}
\begin{Verbatim}[frame=single,framesep=3pt,fontsize=\scriptsize,breaklines=true,breakanywhere=true]
# Task: Develop a shared hand-written spiking neural network for all LIBERO tasks

## Objective

Design and implement a hand-written, event-driven spiking neural network policy from scratch that uses a single network architecture and a single fixed set of parameters to handle all tasks across the four standard LIBERO suites.

The policy must be a genuine spiking neural network: it must use discrete spike events, neuronal membrane-potential/threshold dynamics, and synaptic connections for perception, instruction processing, memory, and control. It must not be a conventional ANN, MLP, Transformer, or symbolic rule system relabeled as a spiking network.

The policy must use fixed weights and manually designed computation structures. It must not use optimizers, trainers, pretrained models, automated weight search, or external services, and it must not write task-specific policies based on task IDs, suite IDs, or individual tasks.

## Inputs and Constraints

At each step, the policy may use only:

- the original language instruction;
- three 384x384 RGB images;
- end-effector position `position` and rotation matrix `rotation`;
- gripper positions `gripper`.

The policy must not receive object ground-truth states, depth maps, semantic segmentation, task/suite IDs, native success flags, or private simulator states. Success may only be read by the evaluator after actions are executed.

## Development Set and Fixed Seed

The four standard suites each contain 10 tasks, for a total of 40 tasks. All tasks use the same fixed development seed `20261223`, which is not from the training set.

Before each environment reset, call `env.seed(20261223)` and then call `env.reset()`. Keep the seed unchanged, do not resample, and do not select among seeds during development. Do not use official initial states as development data.

## Stopping Criterion

Do not stop until all 40 development tasks succeed under the fixed development seed.

\end{Verbatim}
\end{minipage}
\end{center}

\end{document}